\documentclass[10pt,a4paper]{article}

\usepackage[margin=1in]{geometry}
\usepackage{mathptmx}
\usepackage[T1]{fontenc}
\usepackage[utf8]{inputenc}
\usepackage{microtype}
\usepackage{setspace}
\usepackage{graphicx}
\usepackage{booktabs}
\usepackage{longtable}
\usepackage{array}
\usepackage{calc}
\usepackage{etoolbox}
\usepackage{caption}
\usepackage[hidelinks]{hyperref}
\usepackage{xurl}

\makeatletter
\renewcommand\section{\@startsection{section}{1}{0pt}%
  {1.1em plus .2em minus .1em}{0.45em}%
  {\normalfont\fontsize{12}{14}\selectfont\bfseries}}
\renewcommand\subsection{\@startsection{subsection}{2}{0pt}%
  {0.9em plus .2em minus .1em}{0.3em}%
  {\normalfont\fontsize{10}{12}\selectfont\bfseries}}
\renewcommand\subsubsection{\@startsection{subsubsection}{3}{0pt}%
  {0.8em plus .2em minus .1em}{0.25em}%
  {\normalfont\fontsize{10}{12}\selectfont\itshape}}
\makeatother

\usepackage{csquotes}
\usepackage[
  backend=biber,
  style=apa,
  sorting=nyt
]{biblatex}

\begin{document}
\begin{center}
{\fontsize{14}{17}\selectfont\bfseries BioBot: An AI-Powered, Retrieval-Augmented Question-Answering
System for Evidence-Grounded Biomedical Learning\par}
\vspace{0.6em}
{\bfseries Withanage Bhagya Madushani Perera, Dr. Smitha Devidas Kumar\par}
\vspace{0.3em}
\href{mailto:wbmadushani@gmail.com}{wbmadushani@gmail.com},
\href{mailto:Smitha.Kumar@hw.ac.uk}{Smitha.Kumar@hw.ac.uk} \\
School of Mathematical and Computer Sciences \\
Heriot-Watt University, United Arab Emirates\\

\end{center}

\textbf{Abstract:} The rapid growth and complexity of the biomedical literature create an educational challenge, as manually navigating extensive resources can be difficult and time-consuming. This highlights the need for tools that support efficient engagement with biomedical knowledge. This study presents BioBot, an AI-driven interactive companion for self-directed, evidence-based biomedical learning. BioBot combines GPT-4o mini with retrieval-augmented generation (RAG), BAAI/bge-small-en-v1.5 embeddings, FAISS indexing, maximal marginal relevance, and the structured BioASQ 13b dataset. It supports factoid, list, summary, and yes/no questions, aligning with factual recall, knowledge organisation, explanation, and critical evaluation. BioBot generates answers through LLM-only and RAG-supported configurations. Learners can examine retrieved biomedical sources in real time and independently verify the evidence supporting each response. We evaluated both configurations under identical conditions using 340 questions and expert-validated reference answers from the BioASQ 13b golden-enriched test set. Based on question-type-specific metrics, RAG achieved an overall win rate of 77.9\%, including 71.6\% for factoid, 74.7\% for list, 72.5\% for summary, and 93.9\% for yes/no questions. Retrieval and grounding evaluation yielded a Hit@K of 0.9794, mean reciprocal rank of 0.9507, and groundedness of 0.8316. BioBot combines benchmark-evaluated answer generation with learner-facing access to relevant supporting evidence, providing a transparent environment for effective evidence-aware biomedical learning.

\textbf{Keywords:} BioBot, AI-supported learning, Biomedical
education, Large language models, Retrieval-augmented generation

\section{Introduction}
\label{introduction}
Biomedical knowledge includes scientific and clinical information related to human health, diseases, treatments, and medical research. It is distributed across heterogeneous resources, including biomedical question-answering datasets, biomedical research literature, clinical
guidelines, and health information \parencite{jin2023biomedicalqa}. During the COVID-19 pandemic, more than two biomedical articles were published every minute, demonstrating the rapid accumulation of biomedical information \parencite{krithara2023bioasqqa}. Although this knowledge is essential, it can also overwhelm biomedical experts. This volume and complexity make it difficult for learners, researchers, and health professionals to identify and access relevant information. Conventional search engines usually return a set of documents, and users must manually examine them to find the desired information. For example, a learner investigating the relationship between a disease and a particular gene may need to locate, interpret, and compare evidence across several research articles. This process is time-consuming and can be particularly challenging for learners who have not yet developed the domain expertise required to assess the relevance and reliability of biomedical evidence.

Biomedical Question Answering (BQA) is a prominent research area within
Natural Language Processing (NLP) that supports learning and education
by providing efficient access to relevant biomedical information \parencite{athenikos2010biomedical}. These systems aim to automatically generate relevant, concise, and evidence-based answers to biomedical questions by analysing biomedical literature. Existing studies have explored various approaches to biomedical question answering, including traditional information retrieval methods and large language models (LLMs). However, traditional information retrieval methods have several limitations, such as reliance on keyword matching, limited semantic understanding, limited coverage, manual intervention, and incomplete
retrieval \parencite{kolomiyets2011qasurvey}.
Large language models (LLMs) take a more flexible approach by understanding natural-language questions and generating clear answers. These models can
explain ideas, summarise information, and provide conversational
responses, opening new ways for AI to support learning. Still, a clear
answer is not always correct. LLMs sometimes give outdated, irrelevant,
or unsupported information, especially in specialised fields \parencite{lan2025llmbiomedical,tofeeq2025llmhealthcare}. This issue, known as hallucination, is a major concern in biomedical education and professional development. Research studies indicate that LLMs achieve only 50\% accuracy in resolving issues in machine learning code \parencite{kumar2025navigating}. Accuracy is essential in education, as misleading information can reinforce misconceptions and negatively affect learning. Learners might trust answers that sound confident and well-written, even if they lack strong biomedical evidence.

Despite these developments, the literature reviewed shows limited attention to interactive biomedical learning environments that allow learners to compare LLM-only and RAG-supported answers while examining the evidence supporting each response \parencite{jin2023biomedicalqa,amugongo2025raghealthcare}.

To address these issues, this study presents BioBot, an interactive biomedical question-answering system designed to support self-directed, evidence-aware learning.BioBot uses GPT-4o mini in a RAG pipeline based on the structured
BioASQ 13b dataset. The pipeline uses BGE embeddings, a FAISS vector store, and maximal marginal relevance to find relevant and diverse biomedical evidence before generating answers. The system supports four question types: factoid, list, summary, and yes/no. Users can choose either an LLM-only or an LLM + RAG setup, review the sources found, and compare both methods using an interactive evaluation dashboard.

The following sections review relevant literature, describe the methodology and BioBot system, present and discuss the results, and conclude with limitations and future work.

\section{Literature Review}
\label{literaturereview}

BQA research includes classic methods, information retrieval, machine
reading comprehension, knowledge-base methods, and question entailment
\parencite{jin2023biomedicalqa}. From an educational perspective, these
approaches can support learners in accessing, interpreting, organising,
and evaluating biomedical knowledge.

Early systems primarily relied on handcrafted rules and information-retrieval pipelines involving query processing, document retrieval, ranking, and answer extraction \parencite{kolomiyets2011qasurvey}. Although these systems efficiently retrieve documents containing matching terms, keyword-based methods may miss semantically related evidence and require users to examine several documents manually. Machine reading comprehension can identify answers within passages but often requires large annotated datasets. Knowledge-base and graph-based systems represent relationships among biomedical entities more explicitly, although their performance depends on the completeness and accuracy of the underlying knowledge resources.

Large language models (LLMs) offer greater flexibility by interpreting complex questions and generating conversational responses. General-purpose models such as GPT-4 and medically adapted models such as Med-PaLM 2 and OpenBioLLM have been evaluated on biomedical and healthcare tasks \parencite{zhou2025llmbiomedicine}. LLMs can explain concepts and synthesise information, but conversational fluency does not guarantee correctness. Their limitations include hallucination, bias, limited explainability, privacy and security concerns, reliance on static training knowledge, and high computational requirements \parencite{lan2025llmbiomedical,tofeeq2025llmhealthcare}. These limitations are educationally important because learners may accept confident responses without recognising subtle factual errors. Similar concerns arise in other specialised learning contexts. \textcite{kumar2025navigating} found that LLMs frequently missed important pitfalls in machine-learning code, although they provided useful guidance when a problem was correctly identified. This illustrates that AI-generated feedback may appear useful while omitting important domain-specific issues. Learners therefore need mechanisms for verifying generated answers rather than relying solely on the model's apparent authority.

Retrieval-augmented generation (RAG) supports verification by connecting generated answers to external evidence. A RAG system retrieves information relevant to a learner's question and provides it to the LLM as context \parencite{amugongo2025raghealthcare,es2024ragas}. In an educational setting, retrieved material can guide answer generation and provide evidence that learners can examine independently. 

BioASQ provides an established benchmark for biomedical information retrieval and question answering. Its questions are developed by biomedical experts and include reference answers, relevant documents, and supporting snippets \parencite{krithara2023bioasqqa}. The dataset contains factoid, list, yes/no, and summary questions, allowing evaluation across different answer requirements. Its supporting materials also permit retrieval performance to be evaluated separately from final answer generation.

Evaluating BQA and RAG systems requires metrics that address answer quality, retrieval effectiveness, and evidence grounding. Accuracy is an appropriate metric for yes/no questions because it measures whether the system produces the correct binary decision.

\label{bertscore-review}
BERTScore compares generated and reference answers using contextual token embeddings rather than exact lexical matches. BERTScore F1 balances semantic precision and recall, making it suitable when a correct answer expresses the same meaning as the reference using different terminology \parencite{zhang2020bertscore}. However, semantic similarity does not independently establish biomedical factual correctness.
RAG evaluation must additionally assess retrieval and grounding. 
\phantomsection 
\label{hit@k}
Hit@K determines whether relevant evidence appears among the top \(K\) retrieved results while 
\phantomsection 
\label{mrr}
mean reciprocal rank measures how highly the first relevant result is positioned  \parencite{karpukhin2020dpr}. 

\phantomsection 
\label{groundedness}
Groundedness evaluates whether statements in the generated response are supported by the retrieved context. \textcite{es2024ragas} emphasise that retrieval quality, faithful use of context, and final response quality represent distinct dimensions of RAG performance. Evaluating them together provides a more complete assessment than measuring final answer quality alone.

The reviewed literature identifies limited integration of answer quality, retrieval performance, groundedness, and learner access to supporting evidence in biomedical QA evaluation \parencite{amugongo2025raghealthcare,es2024ragas}. This study addresses these gaps through a controlled comparison of LLM-only and RAG-supported configurations while providing users with access to retrieved biomedical sources. The evaluation is limited to system performance and does not directly measure learner outcomes.

\section{Methodology}\label{methodology}

BioBot is implemented as a modular Python-based biomedical chatbot with a React-based interface and an interactive evaluation dashboard. The system supports two answer-generation configurations. In the baseline configuration, a user question is sent directly to the LLM without external evidence. Both configurations use \texttt{GPT-4o mini} as the underlying language model. In the RAG-supported configuration, relevant evidence is retrieved from a knowledge base constructed using the BioASQ 13b training dataset and supplied to the same model as contextual information. Keeping the language model and evaluation conditions consistent across both configurations allows performance differences to be attributed primarily to retrieval augmentation.

\begin{figure}[htbp]
\centering
\includegraphics[width=\textwidth]{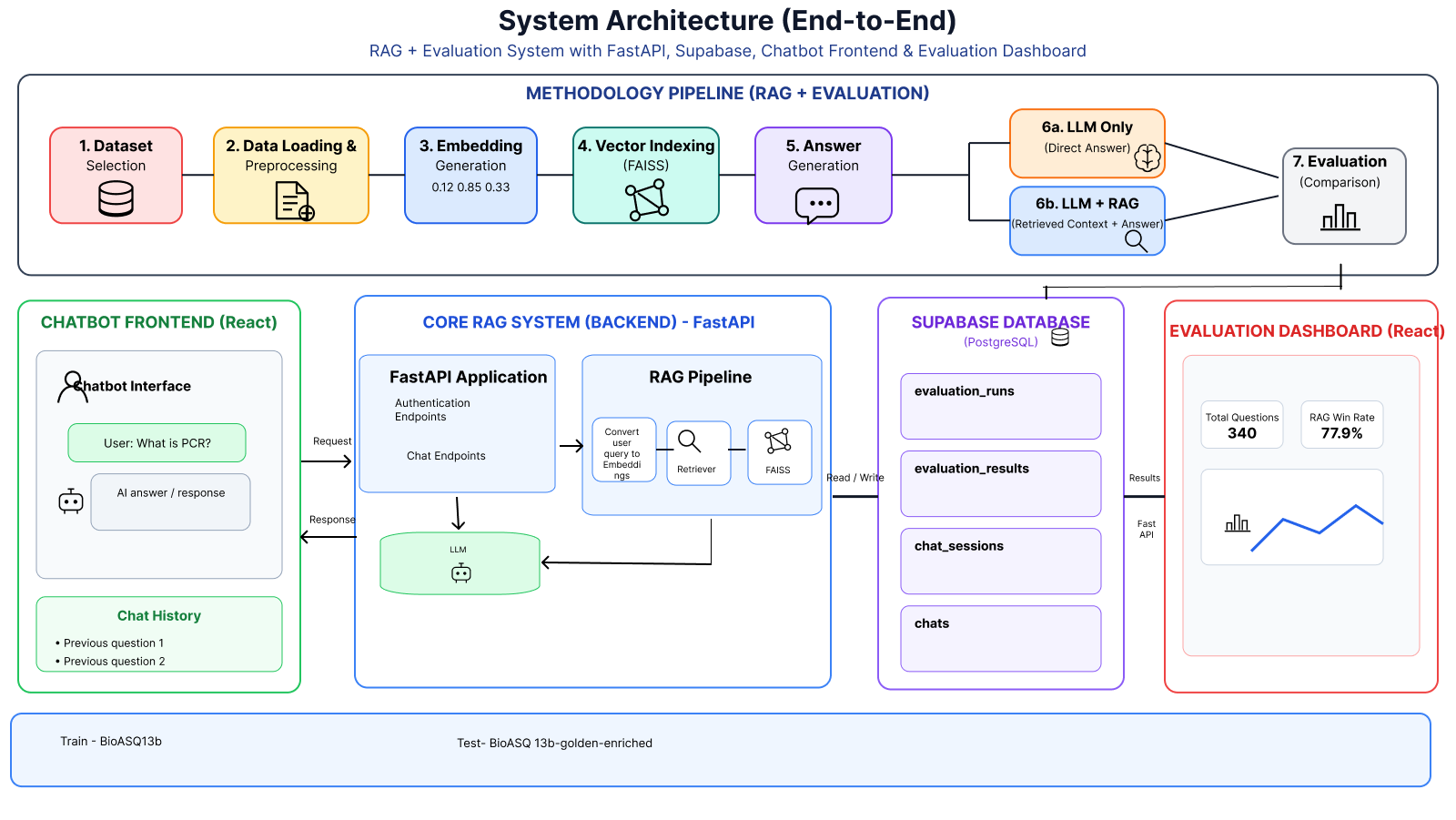}
\caption{BioBot System Architecture}
\label{fig:biobot-architecture}
\end{figure}

The pipeline comprises six main stages: data loading, preprocessing,
embedding generation, FAISS indexing, semantic retrieval, and answer
generation, as shown in Figure \ref{fig:biobot-architecture}. During data preprocessing, BioASQ snippets were extracted along with question identifiers, question types, and source-document information. Text was then converted into
embeddings using \texttt{BAAI/bge-small-en-v1.5}. The embeddings were stored in a FAISS vector index for similarity search. For each question, the similarity search retrieved 12 initial candidate chunks. Maximal marginal relevance then selected five chunks to balance relevance and diversity \parencite{carbonell1998mmr}.

The system automatically classified each input as factoid, list,
summary, or yes/no by examining the question's keywords
before generating an answer. Answer prompts applied format-specific
instructions. Factoid questions required short, exact answers; yes/no
questions required a binary decision followed by a short justification;
list questions required only the expected items; and summary questions
required a concise, evidence-based paragraph. The same question-type
instructions applied to both configurations; the RAG prompt also
included the five retrieved evidence chunks. The RAG interface could
also display retrieved source information, helping users distinguish
evidence-grounded responses from unsupported generation.

The study used the BioASQ 13b training dataset to construct a knowledge
base. It contained 1,600 factoid, 1,459 yes/no, 1,283 summary, and 1,047
list question-answer records. BioBot was evaluated using 340 questions and expert-validated reference answers from the BioASQ 13b gold-enriched test set. The test set contained 340 questions: 95 factoid, 83 list, 80
summary, and 82 yes/no questions. We processed each question through
both configurations under the same settings.
To minimise evaluation leakage, the retrieval knowledge base was
constructed exclusively from the BioASQ 13b training dataset. The
gold-enriched test questions and their reference answers were excluded
from the FAISS index and were used only for evaluation.
\section{ Evaluation}\label{results}
\begin{center}Table 1. Evaluation Dataset by Question Type\end{center}

\begin{longtable}[]{@{}
  >{\raggedright\arraybackslash}p{(\columnwidth - 4\tabcolsep) * \real{0.3139}}
  >{\raggedright\arraybackslash}p{(\columnwidth - 4\tabcolsep) * \real{0.3123}}
  >{\raggedright\arraybackslash}p{(\columnwidth - 4\tabcolsep) * \real{0.3738}}@{}}
\toprule\noalign{}
\begin{minipage}[b]{\linewidth}\raggedright
Question type
\end{minipage} & \begin{minipage}[b]{\linewidth}\raggedright
Number of questions
\end{minipage} & \begin{minipage}[b]{\linewidth}\raggedright
Primary evaluation metric
\end{minipage} \\
\midrule\noalign{}
\endhead
\bottomrule\noalign{}
\endlastfoot
Factoid & 95 & BERTScore F1 \\
List & 83 & BERTScore F1 \\
Summary & 80 & BERTScore F1 \\
Yes/No & 82 & Composite score \\
\end{longtable}

\hyperref[bertscore-review]{BERTScore F1} was the primary metric for
factoid, list, and summary questions. For each question, the generated
response was treated as the candidate answer and the expert-validated
BioASQ answer as the reference. BERTScore precision, recall, and F1 were
calculated for each candidate-reference pair. Scores ranged from 0 to 1, with higher
values indicating greater semantic similarity. Mean scores were calculated
separately for each question type. BERTScore was appropriate because
correct biomedical answers may use wording that differs from the reference
answer \parencite{zhang2020bertscore}.

For yes/no questions, the primary metric was a study-specific composite
score combining accuracy, relevance, and conciseness:

\[
S_{\mathrm{yes/no}} = 0.60A + 0.25R + 0.15C,
\]

where \(A\), \(R\), and \(C\) represent accuracy, relevance, and
conciseness, respectively. Accuracy was assigned a score of 1 when the
generated binary decision matched the expert reference answer and 0
otherwise. Relevance was operationalised as the BERTScore F1 similarity
between the input question and the generated response. Conciseness was
assigned a score of 1 when the explanatory response contained 5--25 words
and 0 otherwise. Accuracy received the greatest weight because producing
the correct binary decision was the primary requirement, while relevance
and conciseness assessed whether the accompanying explanation addressed
the question clearly and briefly.

Retrieval and evidence alignment were evaluated using \hyperref[hit@k]{Hit@5}, \hyperref[mrr]{mean reciprocal rank (MRR)}, and a \hyperref[groundedness]{BERTScore-based groundedness measure}. Hit@5 assessed whether a relevant document appeared among the five retrieved results, while MRR measured the rank of the first relevant document \parencite{karpukhin2020dpr}.A retrieved document was considered relevant when its source identifier matched a gold-relevant document associated with the BioASQ test question. Groundedness was calculated as the BERTScore F1 similarity between each RAG-generated answer and its retrieved evidence, with higher scores indicating greater semantic alignment \parencite{zhang2020bertscore}.

All questions were processed using fixed prompts and identical model settings across both configurations. Each of the 340 questions was evaluated once using both the LLM-only and RAG-supported configurations. The interactive evaluation dashboard stores run-level results, allowing administrators to inspect separate evaluation runs. For each question, RAG was recorded as a win when its primary-metric score exceeded the corresponding LLM-only score. Equal scores were treated as ties.

\section{Results}
This section presents the findings of this study.
The RAG-supported configuration outperformed the LLM-only configuration for
all four question types when assessed using the selected primary metric.
For factoid questions, RAG achieved a mean BERTScore F1 of 0.8318
compared with 0.7666 for the standalone LLM. RAG also achieved higher
BERTScore precision and recall of 0.8275 and 0.8433, respectively,
compared with 0.7396 and 0.7990 for LLM-only responses. These results
indicate improved semantic alignment and occasional exact reproduction
of the expert reference answer.

The RAG primary-metric scores were 0.8415 for list questions, 0.8106 for
summary questions, and 0.9169 for yes/no questions. Across the complete
test set, the RAG-supported configuration achieved a higher primary-metric score for 265 of 340 questions,representing an overall win rate of 77.9\%. The greatest improvement
occurred for yes/no questions, where RAG won 93.9\% of comparisons.

\begin{center}Table 2. RAG Performance by Question Type\end{center}

\begin{longtable}[]{@{}
  >{\raggedright\arraybackslash}p{(\columnwidth - 10\tabcolsep) * \real{0.1799}}
  >{\raggedright\arraybackslash}p{(\columnwidth - 10\tabcolsep) * \real{0.1456}}
  >{\raggedright\arraybackslash}p{(\columnwidth - 10\tabcolsep) * \real{0.1456}}
  >{\raggedright\arraybackslash}p{(\columnwidth - 10\tabcolsep) * \real{0.1456}}
  >{\raggedright\arraybackslash}p{(\columnwidth - 10\tabcolsep) * \real{0.1917}}
  >{\raggedright\arraybackslash}p{(\columnwidth - 10\tabcolsep) * \real{0.1917}}@{}}
\toprule\noalign{}
\begin{minipage}[b]{\linewidth}\raggedright
\textbf{Question type}
\end{minipage} & \begin{minipage}[b]{\linewidth}\raggedright
\textbf{Questions}
\end{minipage} & \begin{minipage}[b]{\linewidth}\raggedright
\textbf{RAG wins}
\end{minipage} & \begin{minipage}[b]{\linewidth}\raggedright
\textbf{LLM primary score}
\end{minipage} & \begin{minipage}[b]{\linewidth}\raggedright
\textbf{RAG primary score}
\end{minipage} & \begin{minipage}[b]{\linewidth}\raggedright
\textbf{RAG win rate}
\end{minipage} \\
\midrule\noalign{}
\endhead
\bottomrule\noalign{}
\endlastfoot
Factoid & 95 & 68 & 0.7666 & 0.8318 & 71.6\% \\
List & 83 & 62 & 0.7928 & 0.8415 & 74.7\% \\
Summary & 80 & 58 & 0.7725 & 0.8106 & 72.5\% \\
Yes/No & 82 & 77 & 0.7014 & 0.9169 & 93.9\% \\
Overall & 340 & 265 & & --- & 77.9\% \\
\end{longtable}

Retrieval quality is the most important part of the evaluation since it
decides the quality of answers generated by BioBot. The high Hit@K value
shows that at least one relevant document was present among the
retrieved results for most questions. The MRR score indicates that
relevant evidence generally appeared near the top of the ranking. The
Groundedness indicates most answers are evidence grounded.

\begin{center}Table 3. Retrieval Evaluation Results\end{center}

\begin{longtable}[]{@{}
  >{\raggedright\arraybackslash}p{(\columnwidth - 4\tabcolsep) * \real{0.2618}}
  >{\raggedright\arraybackslash}p{(\columnwidth - 4\tabcolsep) * \real{0.2618}}
  >{\raggedright\arraybackslash}p{(\columnwidth - 4\tabcolsep) * \real{0.4764}}@{}}
\toprule\noalign{}
\begin{minipage}[b]{\linewidth}\raggedright
\textbf{Metric}
\end{minipage} & \begin{minipage}[b]{\linewidth}\raggedright
\textbf{Score}
\end{minipage} & \begin{minipage}[b]{\linewidth}\raggedright
\textbf{Interpretation}
\end{minipage} \\
\midrule\noalign{}
\endhead
\bottomrule\noalign{}
\endlastfoot
Hit@5 & 0.9794 & Relevant evidence was usually retrieved. \\
MRR & 0.9507 & The first relevant source usually ranked highly. \\
Groundedness & 0.8316 & Most answer content was supported by retrieved
context. \\
\end{longtable}

\section {Bio-Bot}

This section describes the system implemented as part of this research study.
\begin{figure}[htbp]
\centering
\includegraphics[width=0.9\textwidth]{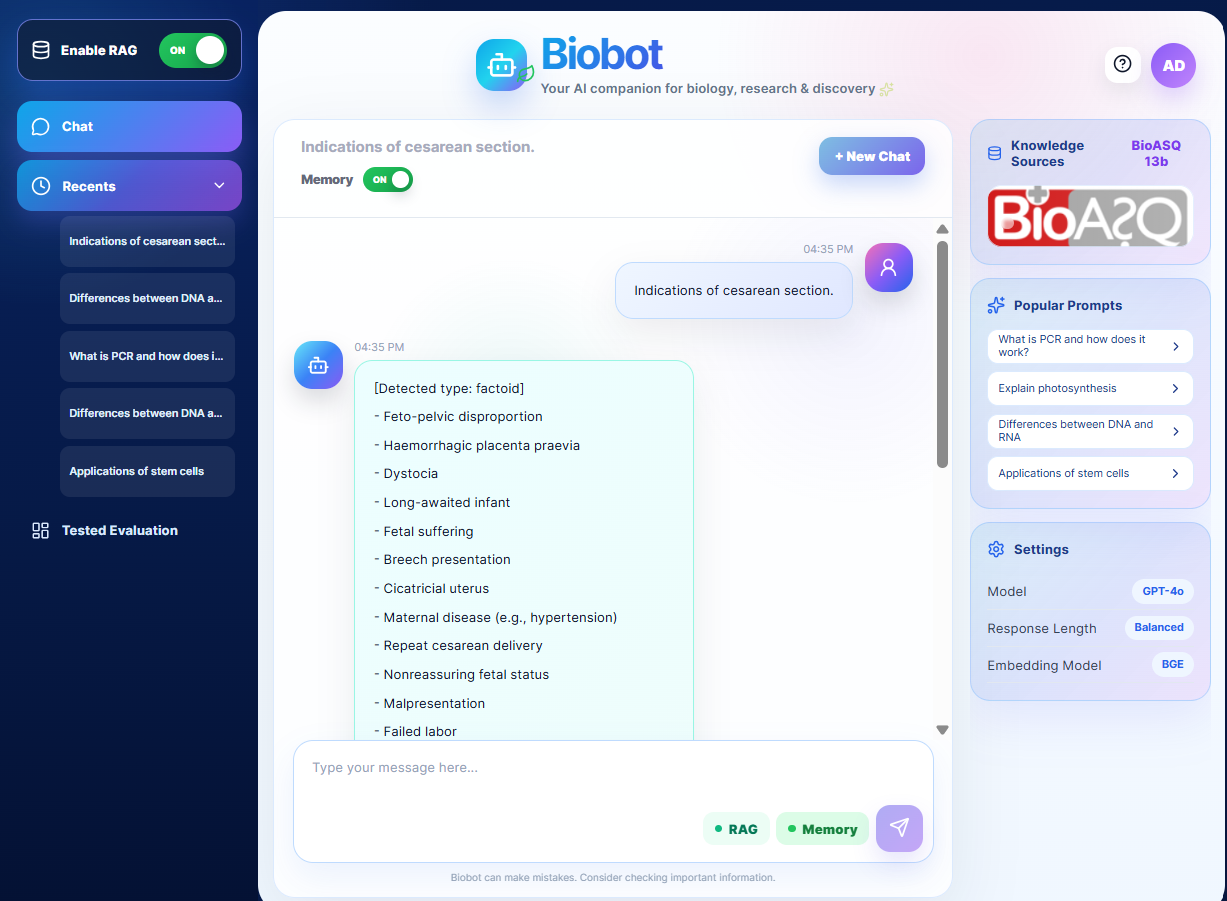}
\caption{BioBot Application}
\label{fig:biobot-application}
\end{figure}

BioBot provides a web-based learning environment in which users can create an account, log in, initiate chat sessions, and submit biomedical questions. Users can enable or disable the RAG and conversational-memory configurations. When memory is enabled, chat messages and session details are stored, allowing users to revisit their five most recent learning sessions. New questions are classified as factoid, list, summary, or yes/no, and BioBot generates responses using either the LLM-only or RAG-supported configuration.

For RAG-supported responses, the interface displays the retrieved biomedical sources alongside the generated answer. This allows users to examine the evidence used by the system rather than relying solely on the generated response. The interface also presents the identified question type and provides access to relevant knowledge sources, frequently used prompts, and system settings. An integrated evaluation dashboard stores run-level results and enables administrators to compare answer-generation and retrieval performance across evaluation runs.

BioBot's learning-oriented design is based on three principal features. First, its question-type support accommodates activities associated with factual recall, knowledge organisation, explanation, and evidence-based decision-making. Second, the availability of LLM-only and RAG-supported configurations enables users to examine how retrieved context affects generated responses. Third, the source display promotes evidence inspection by allowing users to trace RAG-supported answers to retrieved biomedical material. These features establish a functional and transparent environment for future evaluation of BioBot's educational usability and effectiveness.
\section{Discussion}\label{discussion}

The findings support the research hypothesis that integrating RAG with
an LLM and a structured biomedical dataset improves answer accuracy and
reliability compared with the same LLM used alone. Improvements across
all question formats suggest that retrieval was useful not only for
short factual answers but also for lists, summaries, and binary
decisions.The large yes/no win rate suggests that structured evidence and explicit
response instructions were particularly effective for questions
requiring a clear decision.Factoid responses require precise entity selection, list answers require coverage of several items, and summaries require a balance between completeness and
conciseness. Even when relevant evidence is retrieved, context selection
and prompt design affect whether the final answer uses it appropriately.

BioBot can be positioned as a real-time companion for study, research,
discovery and learning. Its question-type controls allow learners to
request a short fact, a list of concepts, a concise synthesis, or a
reasoned yes/no response. The source panel supports evidence checking,
while the option to compare LLM-only and RAG-supported answers can help
demonstrate why grounding matters. The evaluation dashboard also
provides a transparent view of system performance, rather than
presenting AI output as uniformly correct.

The educational value of BioBot does not consist simply in giving
answers, but also in helping learners to follow an evidence-based
approach to inquiry. Students can ask biomedical questions on their own,
investigate unfamiliar areas, and receive replies in the form of
factoids, lists, summaries, or yes/no answers. Factoid questions can aid
in the memorisation of biomedical terminology, genes, diseases,
proteins, and treatments. At the same time, those based on lists and
summaries can help learners organise information and explore the
relationships reported in the research literature. By reviewing the
retrieved snippets and source information, learners can check the
evidence supporting a given answer and determine whether important
claims are from reliable biomedical sources. BioBot also allows users to
compare a response from an LLM alone with one generated based on the
retrieved evidence. This comparison indicates how external context
affects the relevance, detail, and reliability of AI-generated
information. When students review both the answers and the supporting
evidence, they may be encouraged to question fluent responses, spot
unsupported statements, and adopt a more critical attitude when using AI
for studying and conducting biomedical research. This shows that BioBot
provides a pedagogical approach by keeping learners active as they ask,
verify, learn, and challenge.

\begin{center}Table 4. BioBot Features and Learning Applications\end{center}

\begin{longtable}[]{@{}
  >{\raggedright\arraybackslash}p{(\columnwidth - 2\tabcolsep) * \real{0.3601}}
  >{\raggedright\arraybackslash}p{(\columnwidth - 2\tabcolsep) * \real{0.6399}}@{}}
\toprule\noalign{}
\begin{minipage}[b]{\linewidth}\raggedright
\textbf{System feature}
\end{minipage} & \begin{minipage}[b]{\linewidth}\raggedright
\textbf{Potential learning application}
\end{minipage} \\
\midrule\noalign{}
\endhead
\bottomrule\noalign{}
\endlastfoot
Question-type selection & Supports fact recall, concept listing, concise
synthesis, and evidence-based decisions. \\
Retrieved source display & Encourage learners to trace claims to
biomedical evidence. \\
LLM and RAG comparison & Demonstrates differences between ungrounded and
evidence-supported generation. \\
Evaluation dashboard & Builds awareness of accuracy, retrieval quality,
and model limitations. \\
\end{longtable}

A future classroom or professional-learning study could provide learners
with defined biomedical questions, allow them to use BioBot and
conventional resources, and assess answer accuracy, source-verification
behaviour, time on task, perceived trust, and knowledge gain.
Qualitative interviews could examine how users interpret citations and
uncertainty. Such a study would move the work from a technically
evaluated learning-support system to direct evidence about
learning-focused effectiveness.

\section{Conclusion}\label{conclusion}

This study implemented and evaluated an \textbf{`}\emph{AI-Powered,
Retrieval-Augmented Question-Answering System for Evidence-Grounded
Biomedical Learning\textquotesingle{}} combining GPT-4o mini with a RAG
pipeline built from the structured BioASQ 13b dataset. BGE embeddings,
FAISS retrieval, and maximal marginal relevance for retrieval. Compared
with an LLM-only baseline, the RAG configuration achieved better answers
for 77.9\% of 340 questions and outperformed the baseline across
factoid, list, summary, and yes/no formats. High Hit@K, MRR, and
groundedness scores further demonstrated effective evidence retrieval
and support.The results demonstrate that structured retrieval improves
semantic alignment and answer reliability, positioning BioBot as an
interactive pedagogical companion for biomedical learning in the digital
era. Although the implemented system achieved the main objectives, several limitations remain.
The performance of the LLM + RAG depends heavily on the quality of the retrieval chunks.The answers generated from the system may not fully capture biomedical factual correctness, clinical significance, or the completeness of an answer. Therefore, professional human
evaluation by biomedical or domain experts would be valuable for improve the quality of the generated answers.

Future work could explore several potential improvements. A biomedical reranking model can be used to improve the retrieval quality. It helps re-rank the FAISS chunks and more accurately
select the most useful context. The system can be extended to develop some new features,
such as quiz generation and image generation.
According to the results, the system strongly supports the hypothesis of this project. The results demonstrate that integrating Retrieval-Augmented Generation (RAG) with Large Language Models using a structured biomedical dataset improves
the accuracy and reliability of biomedical question answering compared to using LLMs.

\printbibliography[title={References}]
\end{document}